\documentclass[conference]{IEEEtran}
\usepackage[top=54pt, left=54pt, right=54pt, bottom=54pt]{geometry}
\def\IEEEtitletopspace{18pt}
\IEEEoverridecommandlockouts

\usepackage{amsmath,amssymb,amsfonts}
\usepackage{algorithmic}
\usepackage{graphicx}
\graphicspath{imgs}
\usepackage{textcomp}
\usepackage{xcolor}
\def\BibTeX{{\rm B\kern-.05em{\sc i\kern-.025em b}\kern-.08em
    T\kern-.1667em\lower.7ex\hbox{E}\kern-.125emX}}

\usepackage[sorting=none, style=numeric]{biblatex}
\usepackage{orcidlink}

\usepackage{eso-pic}
\AddToShipoutPictureBG*{%
  \AtPageLowerLeft{%
    \raisebox{1.2cm}{\hspace{1.8cm}\parbox{\dimexpr\textwidth\relax}{%
      \footnotesize\color{gray}
      \copyright\ 2026 IEEE. Personal use of this material is permitted. Permission from IEEE must be obtained for all other uses, in any current or future media, including reprinting/republishing this material for advertising or promotional purposes, creating new collective works, for resale or redistribution to servers or lists, or reuse of any copyrighted component of this work in other works.
    }}%
  }%
}

\begin{document}

\title{iCub-LeRobot: A VR Teleoperation Framework for Scalable VLA Dataset Generation\\
\thanks{This work was supported by ANID grants n°21242761 and CIA250006, and FONDEQUIP project EQM190008.}
}

\author{\IEEEauthorblockN{Miguel Rojas \orcidlink{0009-0005-9943-9084}}
\IEEEauthorblockA{\textit{Department of Electronic Engineering} \\
\textit{Universidad Técnica Federico Santa María}\\
Valparaíso, Chile \\
miguel.rojass@usm.cl}
\and
\IEEEauthorblockN{Mauricio Araya \orcidlink{0000-0003-3472-4130}}
\IEEEauthorblockA{\textit{Department of Electronic Engineering} \\
\textit{Universidad Técnica Federico Santa María}\\
Valparaíso, Chile \\
mauricio.araya@usm.cl}
}

\maketitle

\begin{abstract}

The emergence of autonomous skills in humanoid robots requires a deep integration of multimodal sensory streams and motor control. We present \textbf{iCub-LeRobot}\footnote{Project link: \url{https://camada-utfsm.github.io/icub-lerobot/}}, an open-source framework designed to advance cognitive developmental robotics by bridging the iCub humanoid with the modern LeRobot ecosystem. 

While the architecture is designed to support MuJoCo, Gazebo, and real-world environments, we validate our pipeline through a single-arm proof-of-concept in MuJoCo. By providing a low-cost VR teleoperation interface, our system enables the generation of contact-rich, action-contingent datasets. The framework seamlessly captures proprioception, active gaze, and tactile feedback, formatting them directly for training state-of-the-art Vision-Language-Action (VLA) models. By acting as a bridge between human instructional scaffolding and foundation models, iCub-LeRobot provides the cognitive robotics community with the foundational tools to study sensorimotor learning and the future emergence of complex bimanual skills on the iCub robot.
\end{abstract}


\section{Introduction}
The rapid advancement of Vision-Language-Action (VLA) models has created a critical demand for large-scale, high-quality robotic datasets \cite{kawaharazuka_vision-language-action_2025}. While many foundation models rely on simple manipulator data, humanoid robotics requires richer multimodal feedback to handle complex bimanual tasks. Recent studies in developmental robotics emphasize that learning from human demonstration requires a deep integration of proprioceptive and tactile signals to replicate human-like skill acquisition \cite{hiruma_3_2025}. 

We propose \textbf{iCub-LeRobot}, a framework that integrates the iCub humanoid robot \cite{metta2010icub} into the modern ecosystem of foundational models. The iCub is uniquely suited for this task due to its extensive sensory suite: stereo cameras, binaural microphones, and comprehensive proprioception. Our framework enables the collection of joint angles, velocities, hand-tactile information, and gaze positions, which are essential for studying \textbf{active perception} and dexterous manipulation \cite{li_advances_2025}. 

By providing a low-cost VR teleoperation interface via Meta Quest 2, we establish a scalable pipeline for "human-in-the-loop" data collection. Although our current validation relies on a limited dataset to demonstrate feasibility, this architecture facilitates the transition of the iCub from a classical research platform to a cornerstone of modern VLA development.

\section{Related Work}
\subsection{Evolution of iCub Datasets: Toward Sensorimotor Grounding}
The iCub community has a robust history of dataset generation, reflecting a developmental trajectory from passive recognition to active interaction. Early efforts focused on the challenges of humanoid vision in unstructured environments, such as \textit{iCubWorld} \cite{fanello_icub_2013} and \textit{iCubWorld28} \cite{pasquale_teaching_2015}, which benchmarked deep learning for robust recognition. 

While previous efforts in the iCub community have generated valuable datasets—ranging from visual features and object recognition \cite{pasquale_are_2019, kirtay_icub_2020} to mutual gaze estimation \cite{lombardi_toward_2022}, human attention \cite{hanifi_pipeline_2024}, and kinesthetic demonstrations \cite{cauli_autonomous_2018, kim_icub_2018}—these datasets typically isolate specific sensory modalities. Meaning, they lack the synchronized integration of high-DOF proprioception, active vision, and tactile feedback required for modern end-to-end policy learning. Furthermore, existing VLA alternatives (such as the single-arm, vision-only setups prevalent in the Open-X Embodiment dataset) fail to capture humanoid active perception and touch. By formatting this rich, action-contingent sensory suite directly into the actively supported LeRobot ecosystem, iCub-LeRobot provides a scalable, modern alternative that bridges the gap between classical isolated datasets and state-of-the-art foundation models.

\begin{figure*}[htbp]
    \centerline{\includegraphics[width=\textwidth]{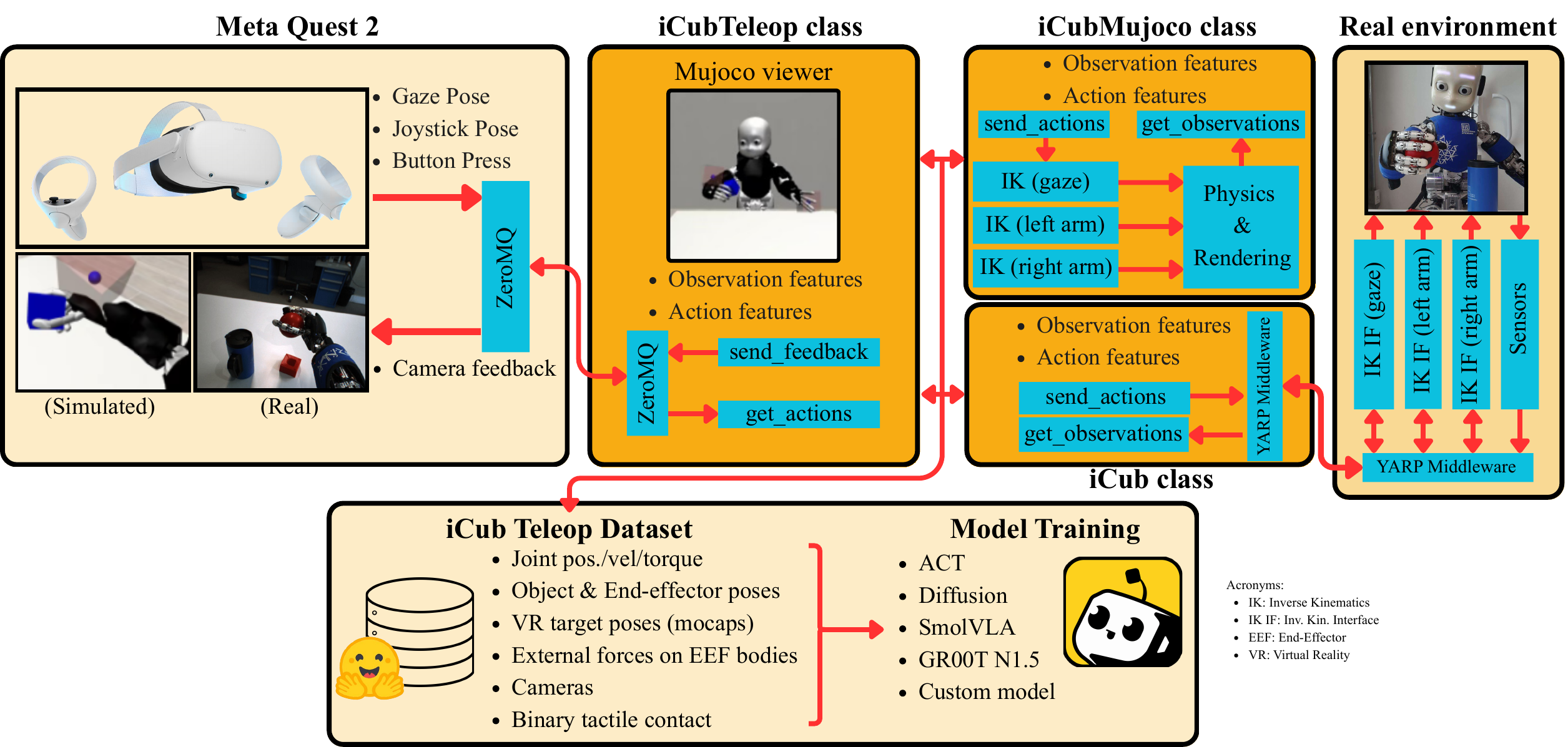}}
    \caption{Overview of the \textbf{iCub-LeRobot} system architecture for human-guided sensorimotor learning. The framework establishes a bidirectional, low-latency communication bridge (ZeroMQ) between the Meta Quest 2 VR interface and the robot execution layer. A shared feature space allows for seamless switching between the MuJoCo digital twin and the physical iCub via YARP. The synchronized multimodal streams (proprioception, vision, and tactile feedback) are natively formatted into the LeRobot dataset ecosystem for training foundational Vision-Language-Action (VLA) models.}
    \label{fig:architecture}
\end{figure*}

\subsection{Teleoperation and Scaffolding on the iCub}
Teleoperation serves as a mechanism for \textbf{instructional scaffolding}, allowing a human ``caregiver" to guide the robot through complex motor tasks. Traditionally, the iCub has relied on the Gazebo-YARP ecosystem \cite{mingo_hoffman_yarp_2014} for simulation and whole-body control 
\cite{penco_robust_2018,penco_multimode_2019,penco_learning_2020,penco_prescient_2023}. While effective, these systems often rely on high-cost, specialized hardware like the XSens MVN suit \cite{xsens_mvn}, limiting accessibility.

Furthermore, traditional simulation engines often struggle with the contact-rich stability required for modern imitation learning. Our framework bridges this gap by integrating the iCub into the MuJoCo physics engine \cite{todorov2012mujoco}, which has emerged as the de facto standard for manipulation benchmarks such as \textbf{LIBERO}, \textbf{MetaWorld} and \textbf{RoboSuite}. By utilizing the LeRobot ecosystem \cite{cadene2024lerobot}, we enable high-performance training pipelines that internalize the human operator's sensorimotor schemes.

\section{System Architecture}

We developed a modular Virtual Reality (VR) teleoperation framework that bridges the Meta Quest 2 headset with the iCub humanoid. The system is designed to enable seamless data collection across different backends. As illustrated in Fig. \ref{fig:architecture}, the architecture is centered around a shared feature state—composed of \textbf{Observation} and \textbf{Action features}—managed by the \textbf{iCubTeleop} class and specific robot implementation classes.

\subsection{Communication and Interface}
The bidirectional communication between the Meta Quest 2 and the framework is handled via \textbf{ZeroMQ}, leveraging the transport layer established in the BeaVR-AP framework \cite{posadasnava2025beavr}. We extended this interface by developing custom functions within the \textbf{iCubTeleop} class to handle high-frequency telemetry. This setup ensures low-latency transmission of operator intent and real-time visual feedback.

\subsection{Observation and Action Feature Spaces}
To ensure consistency across simulated and real environments, we defined a unified state representation. 
The \textbf{Action features} encompass the target poses (Cartesian coordinates and quaternions) for the end-effectors and the 3D position for the robot's gaze. 

The \textbf{Observation features} vary depending on the selected backend:
\begin{itemize}
    \item \textbf{MuJoCo Mode:} Includes joint positions, velocities, and torques; object and end-effector poses; VR target poses (mocaps); external forces on end-effector bodies; camera streams; and binary tactile contact for the thumb, index, and middle fingers.
    \item \textbf{Real iCub Mode:} Currently records joint positions and velocities, end-effector poses, VR target poses, camera feeds, and hand tactile feedback. 
\end{itemize}
Future work includes the integration of whole-body dynamics (joint torques and external wrenches), object pose estimation via superquadric-based methods, and the full enablement of the whole-body electronic skin for both environments.

\subsection{Teleoperation Loop and Active Perception}
The \textbf{iCubTeleop} class facilitates \textbf{active perception} by allowing the operator to guide the robot's attention \cite{luzio_human_2025}. The function \texttt{get\_actions} continuously queries the VR headset to update the Action features. Simultaneously, the \texttt{send\_feedback} function extracts camera frames from the Observation features and transmits them back to the VR visor. This loop ensures the operator remains immersed while providing goal-directed demonstrations.

\subsection{Robot Execution Layer: MuJoCo vs. Real Robot}
The pipeline can switch between the simulated robot (\textbf{iCubMujoco} class) and the physical platform (\textbf{iCub} class) via configuration files. 
\begin{itemize}
    \item In the \textbf{iCubMujoco} class, \texttt{send\_actions} dispatches targets to internal Inverse Kinematics (IK) controllers (gaze and arms). The simulation then steps at a higher frequency than the control rate, after which \texttt{get\_observations} updates the shared state.
    \item In the \textbf{iCub} class, the framework utilizes \textbf{YARP middleware} to communicate with the robot's onboard IK modules and sensor drivers, maintaining the same functional logic as the simulation.
\end{itemize}

\subsection{Dataset Generation and VLA Integration}
A key contribution of this framework is its native integration with the \textbf{LeRobot API} \cite{cadene2024lerobot}. All variables of interest are automatically formatted into Parquet files, generating a standardized dataset ready for hosting on Hugging Face. This compatibility allows for immediate training of state-of-the-art VLA models—such as ACT, Diffusion Policies, or SmolVLA—directly within the LeRobot ecosystem, closing the loop from human demonstration to autonomous policy execution.

\section{Validation, Dataset Generation and VLA training}

To evaluate the effectiveness of the \textbf{iCub-LeRobot} framework, we conducted a systematic validation focused on the end-to-end pipeline, from VR-guided data collection to autonomous policy execution.

\subsection{Scalable Dataset Generation in MuJoCo}
The dataset was generated using the MuJoCo physics engine to ensure a controlled environment for pipeline verification. This approach allowed us to validate the synchronization between VR inputs and the iCub's high-DOF control loops while mitigating hardware risks and ensuring safety during current maintenance intervals of the physical platform. 

For benchmarking, we adapted the \textit{Block Lifting} task from the \textbf{Robosuite} ecosystem \cite{robosuite2020}. We recorded a total of 50 demonstrations, utilizing the immersive VR interface to provide the necessary instructional scaffolding for these complex bimanual interactions. Each episode was recorded at a control frequency of 50 Hz, while the simulation physics ran at 200 Hz to ensure contact stability.

Additional task and episode parameters are summarized in Table \ref{tab:task_params}. The 0.65m threshold guarantees a 5~cm lift above the table surface, while the 1D action command maps directly to predefined multi-joint finger synergies

\begin{table}[htbp]
\caption{RoboSuite-to-iCub Block Lifting Task Parameters}
\begin{center}
\begin{tabular}{l@{\hspace{5pt}} c p{1.5em}}
\hline
\textbf{Parameter} & \textbf{Value / Configuration} & \textbf{Unit} \\
\hline
Target object size & $5 \times 5 \times 5$ & cm \\
Object spawn workspace & $10 \times 10$ & cm \\
Table surface height & $0.60$ & m \\
Robot root height & $0.63$ & m \\
Initial posture & Predefined via config file& -- \\
Success condition & Object height $\ge 0.65$ & m \\
Max episode duration & 600 & steps \\
Control / Physics freq. & 50 / 200 & Hz \\
Gripper mapping (1D to multi-joint) & Predefined via config file& -- \\
\hline
\end{tabular}
\label{tab:task_params}
\end{center}
\end{table}

\subsection{VLA Model Configuration}
Our framework records a comprehensive set of observation features—comprising a $99$-dimensional scalar state and three synchronized visual streams of dimension $320 \times 3 \times 240$—alongside an $11$-dimensional action space. For the training of the Vision-Language-Action (VLA) model, the input space was organized into proprioceptive, exteroceptive, and visual signals to facilitate the learning of sensorimotor contingencies. The exact dimensional breakdown and feature definitions for both the observation and action spaces are summarized in Table \ref{tab:vla_configuration}.

\begin{table}[b]
\caption{VLA Model Observation and Action Space Configuration}
\begin{center}
\begin{tabular}{l@{\hspace{5pt}}l@{\hspace{2pt}}c@{}}
\hline
\textbf{Category} & \textbf{Feature Description} & \textbf{Dim ($D$)} \\
\hline
\multicolumn{3}{c}{\textbf{Observation Space (Scalars: 99, Visual: 3 streams)}} \\
\hline
Propio. & Joint positions & 22 \\
Propio. & Joint velocities & 22 \\
Propio. & Joint torques & 22 \\
Propio. & Left \& Right EEF poses (pos + quat) & 14 \\
Extero. & Object pose (ground truth) & 7 \\
Extero. & Estimated external forces on EEFs & 6 \\
Extero. & Binary tactile contact (3 fingers $\times$ 2 hands)& 6 \\
Extero. & Egocentric, hand \& front cams & $3\!\! \times\!\! (320\!\!\times\!\! 3\!\! \times\! \!240)$ \\
\hline
\multicolumn{3}{c}{\textbf{Action Space (Total Dimensions: 11)}} \\
\hline
Target & Right EEF target pose (pos + quat) & 7 \\
Target & Gripper aperture command & 1 \\
Target & Gaze IK target position (3D) & 3 \\
\hline
\end{tabular}
\label{tab:vla_configuration}
\end{center}
\end{table}

Although the framework natively logs full bimanual observations detailed above, the validation task was restricted to right-arm actions. This constraint was driven by hardware availability during development and technical conflicts between independent Cartesian controllers competing for shared torso joints, which caused unintended trajectory deviations. Consequently, the policy's action space was limited to a single arm, a limitation that directly motivates our proposed future transition to a unified whole-body control scheme.

\subsubsection{Training Parameters}
We trained a \textbf{SmolVLA} policy based on the \textit{SmolVLM2-500M} architecture. The training was conducted for $20.000$ steps (5 hours of training) with a batch size of $22$ and a learning rate of $1\times10^{-4}$ using the AdamW optimizer. To handle the temporal complexity of manipulation, we employed an \textbf{Action Chunking} strategy with a chunk size of $50$ steps, allowing the model to predict smooth trajectories rather than independent points. The training utilized a cosine decay scheduler with a $1.000$-step warmup period. The hardware for training was a done on a consumer RTX-3070 8GB GPU, 128GB of RAM and a Intel Core i9-14900KF.

\subsection{Experimental Results}

The performance of the trained policy was evaluated across $100$ autonomous trials, each lasting a maximum of $20$ seconds. A trial was deemed successful if the robot lifted the target block to a height exceeding $0.65$ meters and maintained that position for at least $1.0$ second.

Quantitative evaluation demonstrates that, despite relying on a limited dataset of only 50 human demonstrations, the model achieved a success rate of $59.0\%$ while operating at a stable control frequency of $30$ Hz.

This metric is reported as an end-to-end pipeline validation, rather than a comparative benchmark against ACT or Diffusion Policies.
%%%
Furthermore, the learned policy exhibited a 

reliable kinematic coordination, completing the task with a mean time to success of just $2.68$ seconds. These metrics highlight the model's ability to effectively internalize the mapping between visual cues, hand-tactile feedback, and motor actions, establishing a strong baseline for the role of multimodal integration in robust humanoid grasping.

Despite these results, an analysis of the failure cases (41\%) reveals three primary causes. A notable portion of the failures was traced to an undetected simulation artifact during model's evaluation: the target object occasionally spawned in direct collision with the iCub's arm, causing the physics engine to eject the object out of the reachable workspace upon initialization. The remaining failures were primarily attributed to perceptual errors, where the policy failed to accurately locate the object, and unstable grasping execution that resulted in the block slipping during the lifting phase.

\begin{figure}[htbp]
    \centerline{\includegraphics[width=\columnwidth]{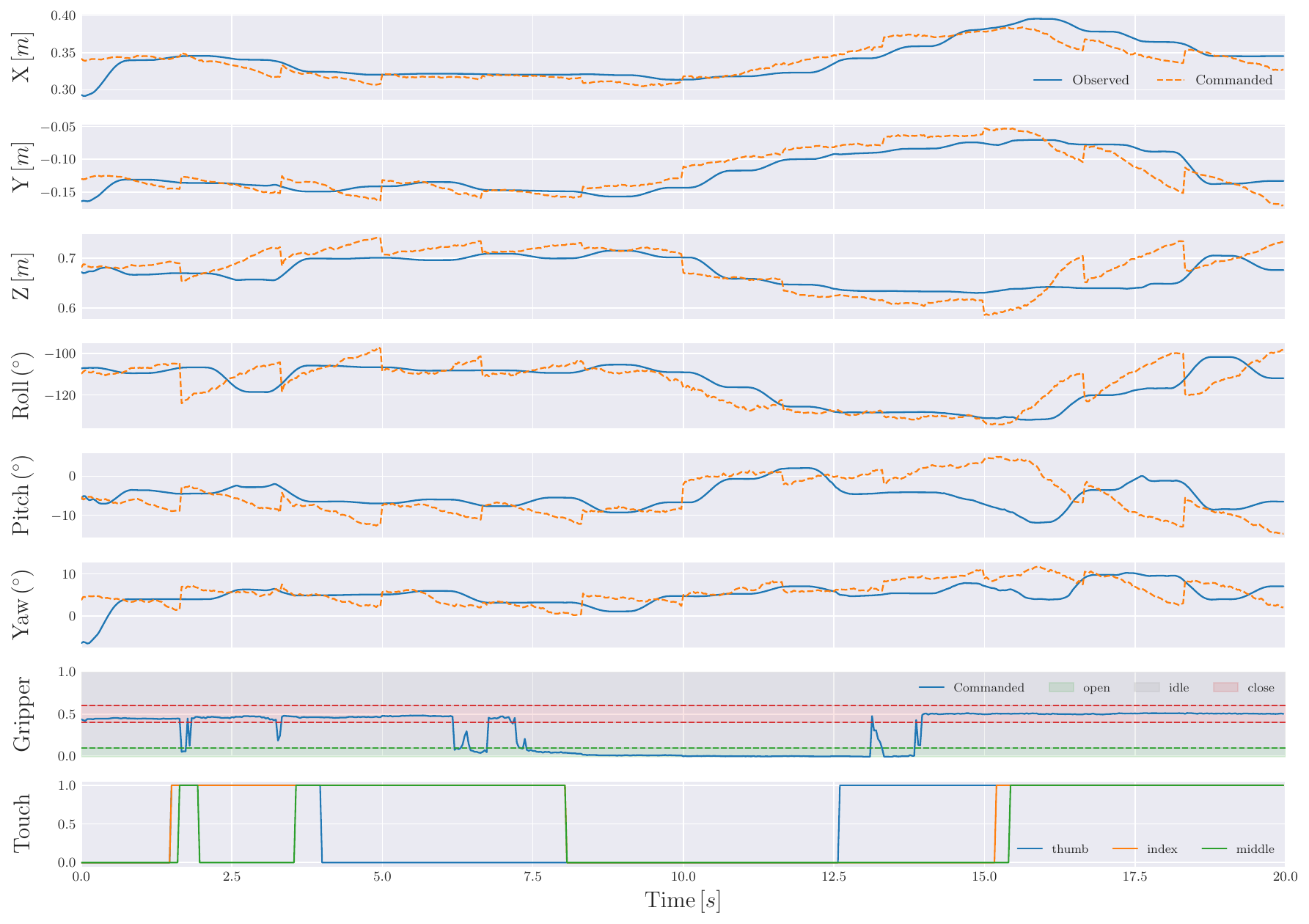}}
    \caption{Emergence of sensorimotor contingencies in a successful Block Lifting episode. The graphs detail the right-hand end-effector's target poses generated by the SmolVLA policy versus the executed trajectory, synchronized with the onset of binary tactile feedback upon successful object contact.}
    \label{fig:block_lift_task_timeline}
\end{figure}

Fig. \ref{fig:block_lift_task_timeline} illustrates the actions executed by the SmolVLA model during a single episode. Regarding the target pose, because the model predicts action chunks of 50 control steps, the transitions between consecutive chunks are not perfectly continuous, occasionally generating minor discrete jumps in the commanded trajectory. However, because the underlying Cartesian controller is configured to execute time-parameterized trajectories (with a 1-second duration), these noisy commands are effectively smoothed out by the system's low-level control. 

\begin{figure}[htbp]
    \centerline{\includegraphics[width=\columnwidth]{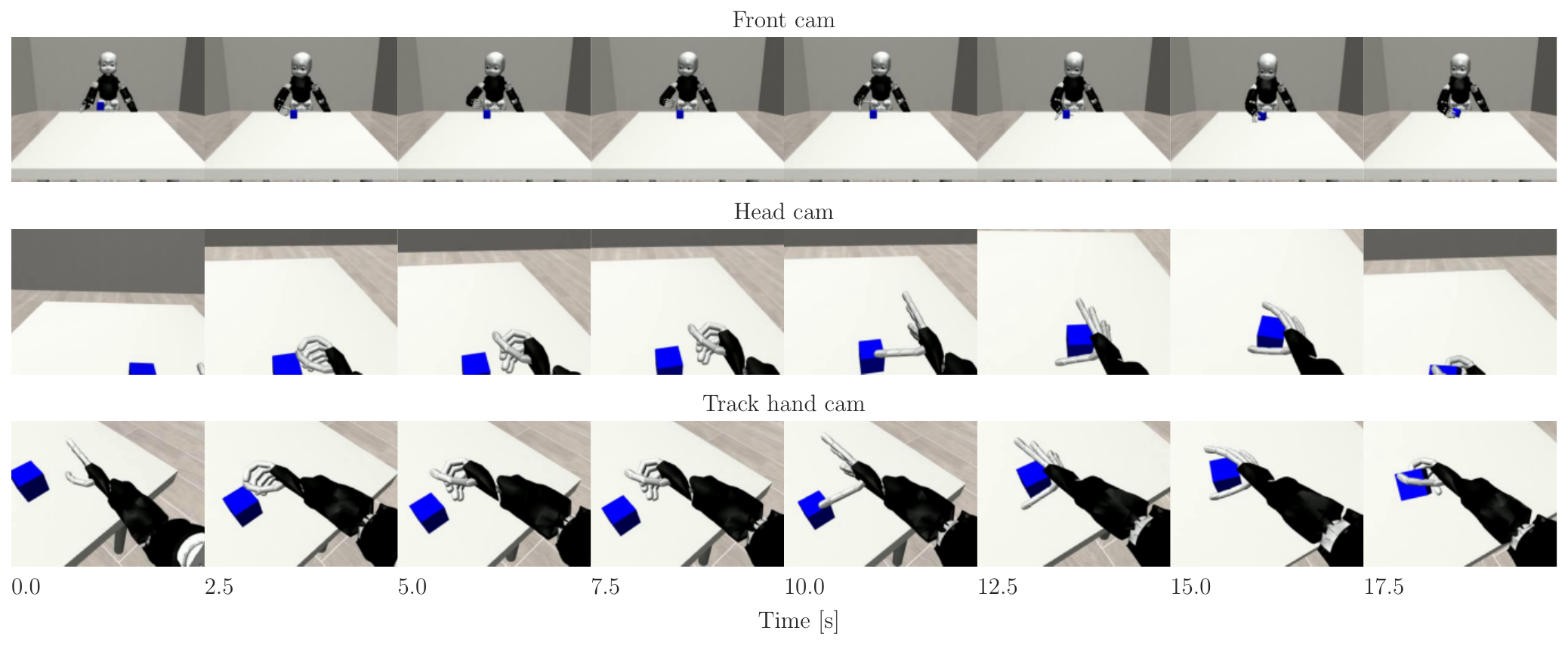}}
    \caption{Active perception and visual scaffolding during execution. The frame sequence illustrates the multi-perspective visual context (exteroceptive and egocentric) utilized by the SmolVLA model to guide the reaching and grasping phases.}
    \label{fig:block_lift_task_frames}
\end{figure}

Furthermore, the model successfully learned the implicit operational thresholds for the gripper: predicting values $\leq0.1$ to close the hand, $0.4 \leq \text{gripper} \leq 0.6$ to open it, and defaulting to an idle state for other values. Finally, the tactile sensor measurements closely align with the sequence of physical interactions depicted in Fig. \ref{fig:block_lift_task_frames}. 

Note that tactile feedback was included strictly to demonstrate that the framework supports these data streams, not to evaluate its quantitative impact on manipulation.

A supplementary video showcasing both the VR-based teleoperation demonstrations and the autonomous execution of the trained model is provided. To support the broader research community in training end-to-end policies for the iCub, the resulting dataset, associated open-source codebase, and supplementary materials will be centralized on our project website: \url{https://camada-utfsm.github.io/icub-lerobot/}.

\section{Discussion}

The integration of Vision-Language-Action (VLA) models into the cognitive robotics community represents a pivotal step toward understanding how human-like skills arise from continuous, multimodal self-learning. While foundation models have demonstrated a remarkable capacity to extract semantic context from massive datasets, their application in developmental humanoid robotics has been bottlenecked by the lack of embodied, contact-rich data collection pipelines. \textbf{iCub-LeRobot} bridges this gap by democratizing the generation of action-contingent datasets, effectively acting as a translational tool between classical cognitive robotics platforms and modern AI ecosystems.

Consequently, scaling the dataset significantly beyond our initial 50 episodes is highly feasible. The use of consumer-grade VR hardware and automated logging via the LeRobot API eliminates traditional logistical bottlenecks in humanoid data collection. This inherent scalability allows future research to easily gather thousands of demonstrations, enabling the community to empirically evaluate if complex bimanual sensorimotor skills follow standard VLA scaling laws.

From a biological and developmental perspective, our framework facilitates the study of \textit{hierarchical sensorimotor architectures}. In biological organisms, motor control is distributed: the higher cortex handles semantic planning, intention, and multimodal attention; the motor cortex generates action primitives; and the spinal cord manages low-level reflexes and physical compliance. By utilizing VLA models as the \textbf{high-level cognitive policy}, our architecture draws functional inspiration from this biological hierarchy. As demonstrated in our results, the VLA model predicts action chunks in task space (mid-level motor primitives), while the underlying Cartesian and position controllers act as the spinal reflexes, effectively smoothing out noisy high-level commands. This separation of concerns allows researchers to study high-level embodied cognition—such as tactile-visual alignment and active perception—without being bottlenecked by low-level control instability.

Furthermore, the necessity of this framework is strongly underscored by recent trajectories in the ICDL community. Several foundational aspects of cognitive development, such as instructional scaffolding \cite{gros_shift_2025}, often rely on human-guided learning paradigms, which our VR teleoperation interface natively provides. Similarly, recent studies exploring developmental visual attention \cite{hiruma_3_2025}, human scanpath prediction \cite{luzio_human_2025}, and vision-based tactile compliance \cite{li_advances_2025} highlight the critical need for multimodal sensory integration. However, integrating these isolated modalities (gaze, tactility, and vision) into generalized, autonomous policies is frequently relegated to future work due to pipeline complexities.

By providing synchronized, high-frequency streams of foveated visual search, proprioception, and hand-tactile feedback formatted specifically for the LeRobot API, our framework provides the missing link. It empowers researchers to transition from isolated perceptual studies to generalized, end-to-end cognitive architectures, utilizing models like ACT, Diffusion Policies, or SmolVLA to realize the long-term goals of developmental robotics.

\section{Conclusions and Future work}

We presented \textbf{iCub-LeRobot}, a modular and scalable VR teleoperation framework designed to bridge the gap between high-fidelity humanoid hardware and modern imitation learning ecosystems. By utilizing a shared feature space and ZeroMQ-based communication, our system provides a robust pipeline for generating contact-rich, action-contingent datasets. The seamless integration with the LeRobot API facilitates the creation of ML-ready datasets, providing the essential "scaffolding" required to train Vision-Language-Action (VLA) models capable of internalizing human-like sensorimotor schemes.

Our current implementation successfully synchronizes high-frequency proprioception, active gaze, and hand-tactile feedback within a simulated MuJoCo environment, as demonstrated by the successful training of a SmolVLA policy for a single-arm block-lifting task. This establishes a strong baseline for studying the emergence of cognitive skills through multimodal alignment.

Looking forward, our research will expand this framework across three primary dimensions:
\begin{enumerate}
\item \textbf{Whole-Body Bimanual Cartesian Control:} We aim to transition from independent arm kinematics to a unified, whole-body bimanual Cartesian control scheme. This will allow for more fluid, human-like manipulation and better utilization of the iCub's redundant degrees of freedom during complex tasks.
\item \textbf{Real-World Robot Integration:} We will deploy the framework on the physical iCub platform. This key step will allow us to evaluate the sim-to-real transferability of the trained VLA policies and investigate the robustness of the learned sensorimotor contingencies in unstructured, real-world environments.
\item \textbf{Torque-Based Policy Learning:} Currently, the policies output kinematic targets. Future iterations will integrate multibody dynamics, leveraging libraries such as \textbf{iDynTree}, to enable torque-based policy learning. This shift is essential for studying compliance, force regulation, and sophisticated physical interaction in cognitive robotics.
\end{enumerate}

\section*{Acknowledgment}
The authors acknowledge Ignacio Ávila S., undergraduate student at Universidad Técnica Federico Santa María, for his technical support in the development of the VR teleoperation interface and the execution of the MuJoCo simulation experiments.

Gemini was used for English language editing; the authors reviewed and assume full responsibility for the final text.
\printbibliography

\end{document}